\RequirePackage{fix-cm}
\documentclass[review,11pt,authoryear,a4paper]{elsarticle}

\usepackage[T1]{fontenc}
\usepackage{geometry}
\usepackage{setspace}
\AtBeginDocument{\doublespacing}
\newcommand{\auditcaption}{}
\usepackage{amsmath,amssymb}
\usepackage{booktabs,tabularx}
\usepackage{graphicx}
\usepackage{microtype}
\usepackage[hidelinks]{hyperref}
\journal{Ocean Engineering}

\newcommand{\AuthorNames}{Cosimo Distante}
\newcommand{\CorrespondingEmail}{cosimo.distante@cnr.it}
\newcommand{\AuthorInstitution}{Institute of Applied Sciences and Intelligent Systems, National Research Council of Italy (CNR-ISASI)}
\newcommand{\AuthorCity}{Lecce}
\newcommand{\AuthorCountry}{Italy}
\newcommand{\AuthorContributions}{\textbf{Cosimo Distante:} Writing -- original draft, review \& editing, Visualization, Validation, Software, Methodology, Investigation, Formal analysis, Data curation, Conceptualization.}
\newcommand{\FundingStatement}{This research was funded by AI4Nature  CUP B29H26000110007 from the Italian Ministry of University and Research, grant number~QIIR112-00041.}
\newcommand{\CompetingInterests}{The author declares that he has no known competing financial interests or personal relationships that could have appeared to influence the work reported in this paper.}
\newcommand{\AIReviewStatement}{Grammarly assisted with English corrections. OpenAI Codex (GPT-6) assisted with graphics generation.}

\makeatletter
\def\ps@pprintTitle{\let\@oddhead\@empty\let\@evenhead\@empty\def\@oddfoot{\hfil\thepage\hfil}\let\@evenfoot\@oddfoot}
\makeatother
\begin{document}
\begin{frontmatter}
\title{SAIL-JEPA: Bounded Latent Cost Augmentation for Nonlinear Predictive Control of Autonomous Sailboats under Plant Mismatch}

\author[aff1]{\AuthorNames\corref{cor1}}
\ead{\CorrespondingEmail}
\cortext[cor1]{Corresponding author.}
\affiliation[aff1]{organization={\AuthorInstitution},addressline={Campus Universitario Ecotekne, Via Monteroni snc},city={\AuthorCity},postcode={73100},country={\AuthorCountry}}

\begin{abstract}
When can a learned forecast change a sailing decision, and does that change improve navigation? SAIL-JEPA uses a joint-embedding predictive architecture to forecast vessel motion over 20\,s for candidate rudder and wingsail flap commands. A physical model screens the commands. A convex quadratic fitted to their forecast scores augments the nonlinear predictive control objective. Bounding its coefficients limits which physical preferences can be reversed before flap trim. In six-degree-of-freedom simulations across 17 routes and ten operating conditions, the complete system completed 168 of 170 missions, compared with 166 for calibrated control. Solver policy and trim also differed. A factorial experiment attributed one coastal recovery to the learned correction. In a separate comparison on 16 routes with a shared solver policy, the physical objective achieved the highest completion rate (86.11\%), followed by joint-embedding (84.72\%) and supervised models (83.80\%). Across 117 jointly completed cases, joint-embedding models reduced pooled passage time by 0.43\% relative to physics. Omitting the offshore training route reversed this difference. The bounded interface makes individual interventions auditable, while the evidence for a navigation benefit remains route dependent.

\end{abstract}

\end{frontmatter}

\section{Introduction}

Wind propulsion can support long-endurance autonomous survey missions, but it couples control authority to the environment \citep{anyang2021}. The craft can make progress toward an upwind waypoint only by choosing and maintaining viable sailing courses while respecting chart and actuator constraints \citep{dong2021}. Wind, current, and waves influence whether a locally feasible heading yields positive progress over ground. This distinction matters in a waypoint mission because heading tracking alone can coexist with substantial time spent moving away from a waypoint \citep{sang2026}.

\citet{dasilvacorrea2027usv} used action-conditioned latent forecasts to rank maneuvers on recorded vessel video. In sailing, even a small rudder change can alter subsequent exposure to wind and current. Can such forecasts improve the choice between commands of similar physical cost, and does that choice affect arrival? We investigate these questions with a joint-embedding predictive architecture (JEPA) \citep{lecun2022path,assran2023, bardes2024revisiting} coupled to nonlinear model predictive control (NMPC) \citep{grune2016nonlinear}.

\begin{figure}[tbp]
\centering
\includegraphics[width=0.82\linewidth]{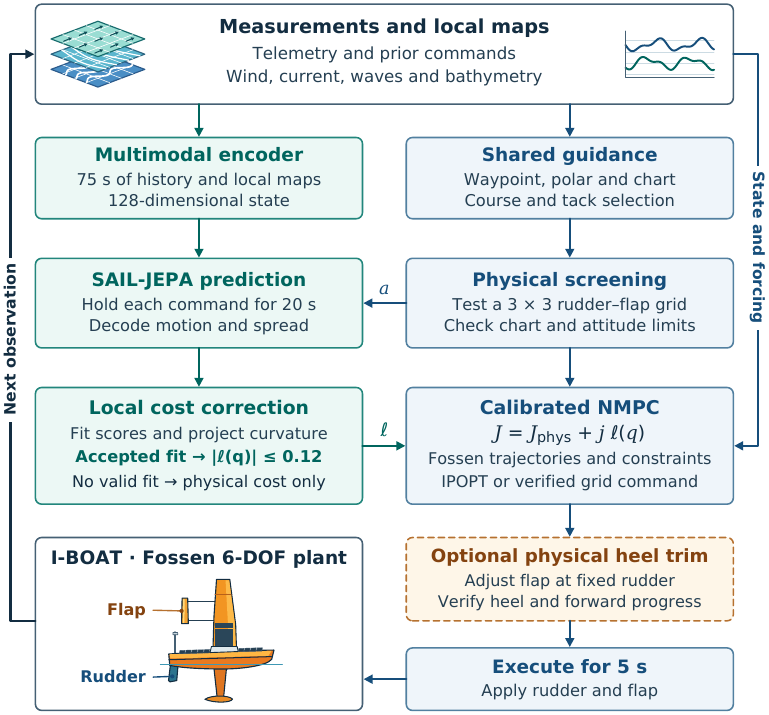}
\caption{Closed-loop control of simulated I-BOAT \citep{mankina2025iboat}. State and forcing feed guidance and physical prediction directly. For an accepted fit, $j$ switches the correction off or on while retaining the same command bounds. A rejected fit triggers physical control. After optional heel trim, the vessel executes one interval.}
\label{fig:architecture}
\end{figure}

Our main contribution is an interface between a learned forecast and a continuous, constrained controller (Figure~\ref{fig:architecture}). A calibrated model screens a small set of rudder and flap commands. We convert the corresponding forecast scores into a local quadratic cost and bound the change it can induce in any pairwise cost difference. This construction lets us set the correction to zero after fitting, with the same control limits, solver policy, and guidance. Comparing the pairwise bound with observed reversals separates the opportunity to intervene from the benefit of doing so.

SAIL-JEPA v1 combines 75\,s of telemetry and applied commands with weather and bathymetry. A variational predictor and a jointly trained physical decoder forecast motion for each candidate over 20\,s. An auxiliary branch learns route structure over longer horizons. The physical guide selects the course and tack. The simulator executes the chosen command for 5\,s and returns the next observation.

We separate three empirical questions. Does the forecaster predict motion accurately? Does the augmented objective rank actions by their realized loss? Do the resulting decisions improve arrival, passage time, or heel? A complete-system benchmark, a factorial ablation, and a matched comparison with supervised learning address different parts of these questions. The main experiments use v1 throughout. Appendix~\ref{app:v2} describes an exploratory extension with a different observation model.

\section{Related work}
\label{sec:related-work}

\subsection{Sailboat guidance and marine model-based control}

Autonomous sailing separates choosing a feasible course from the actuation needed to hold it. Upwind progress depends on available tacks, speed loss during maneuvers, and the difference between motion through water and motion over ground. Surveys of sailboat design and navigation describe how guidance, sensing, and actuator control interact under these constraints \citep{anyang2021,mankina2025sailreview}. Within predictive control, \citet{dong2021} combine Gaussian-process-based course prediction with current-compensating guidance. \citet{pinnsail2025} assess a physics-informed sailboat model on free-sailing data and numerically evaluate the associated predictive controller. \citet{sang2026} combine event-triggered NMPC with adaptive reference generation and report sea trials. These approaches place learning or adaptation in the prediction model or reference generation. SAIL-JEPA tests a learned term in the control objective with the waypoint guide and physical prediction model shared between the compared controllers.

Work on unmanned surface and underwater vehicles illustrates other uses of learning. \citet{zhang2026usvcomp} estimate unresolved dynamics from recent measurements, incorporate the correction into the MPC model, and test path tracking in sea trials. \citet{jin2026swim} use a learned world model to generate imagined transitions for training formation-control policies in simulated marine environments. A hybrid Fossen model with a learned residual has also been evaluated in simulation for replanning maneuvers on thruster-driven underwater and surface vehicles \citep{buchholz2026marinewm}.

\subsection{Latent world models for control}

The marine world-model review by \citet{dokkar2026oceanwm} distinguishes representation learning, temporal prediction, conditioning on actions or external forcing, and using predictions for planning. It also distinguishes fixed predictors from models that adapt during deployment and separates simulation, model-scale experiments, and field trials as levels of evidence. Evidence for long-duration operation and safe deployment-time adaptation is limited in the surveyed work. In this study, archived wind, current, and wave fields provide context for predicting vessel response, which is evaluated in closed-loop marine simulation.

World models also differ in what their forecasts are trained to predict. Dreamer learns stochastic latent dynamics with reconstruction and reward supervision and trains a policy on imagined trajectories \citep{hafner2025dreamer}. Joint-embedding predictive architectures learn by predicting target representations. I-JEPA uses this objective on image regions \citep{assran2023}. V-JEPA~2 combines action-free video pretraining with action-conditioned post-training for robot planning \citep{assran2025vjepa}. Planning with Latent Dynamics Models (PLDM) shows how a JEPA trained on offline trajectories can support goal-conditioned navigation \citep{sobal2025pldm}. AdaJEPA updates selected model parameters from recent transitions during receding-horizon control \citep{wang2026adajepa}. In the evaluated SAIL-JEPA controller, incoming measurements update the latent context at each step, and model weights are fixed after offline training.

H-JEPA passes latent subgoals from coarse to finer planning levels \citep{zhang2026hjepa}. SAIL-JEPA uses a related separation of time scales, with the upper branch providing auxiliary supervision during training. The common sailing guide supplies the reference during navigation. Var-JEPA motivates the use of conditional latent distributions \citep{gogl2026varjepa}. We combine a variational objective with predictive and physical supervision for action sequences. SkyJEPA decodes physical states from frozen latent representations \citep{rao2026skyjepa}. Here the decoder trains jointly with the encoder and predictor, so errors in physical quantities also shape the representation.

In \citet{dasilvacorrea2027usv}, a displacement readout contributes to the offline ranking of seven image-plane curves associated with three propulsion categories. The reported switching rate fell from 0.081 to 0.054 per decision on recorded video from Guanabara Bay. Both studies score actions using predicted motion. The earlier evaluation uses real observations with a fixed sequence. Here the screened samples define a cost surface in actuator space, physical rollouts determine feasibility, and the simulated response to the optimized command determines the next observation. Switching frequency on video and waypoint completion in simulation measure different outcomes.

Learning can also target the control objective. In actor--critic MPC, a neural network produces cost parameters for a differentiable controller trained through reinforcement learning \citep{romero2026acmpc}. In SAIL-JEPA, the network learns to predict vessel motion from simulated trajectories. The controller constructs a local cost from those forecasts at each eligible cycle. This design lets us set the correction to zero after fitting while retaining the same forecast checks and numerical procedure.

\section{Methods}
\label{sec:methods}

\subsection{Executed plant, physical prediction and guidance}

The simulated craft uses a six-degree-of-freedom relative-motion model in the Fossen formulation \citep{fossen2021}. Let $\boldsymbol\eta=(N,E,z,\phi,\theta,\psi)$ denote pose in a local north--east--down frame and $\boldsymbol\nu_r=(u_r,v_r,w_r,p,q,r)$ denote water-relative body velocities and angular rates. With locally uniform current $\boldsymbol c^n$ in navigation coordinates, the force balance and kinematics are
\begin{align}
\dot{\boldsymbol\eta} & = J(\boldsymbol\eta)\boldsymbol\nu_r + [ (\boldsymbol c^n)^\mathsf{T},0,0,0]^\mathsf{T}, \\
M\dot{\boldsymbol\nu}_r & + C(\boldsymbol\nu_r)\boldsymbol\nu_r + D(\boldsymbol\nu_r,H_s)\boldsymbol\nu_r + g(\boldsymbol\eta)
= \tau_{\mathrm{wing}}+\tau_{\mathrm{rudder}}+\tau_{\mathrm{wave}} .
\label{eq:fossen-plant}
\end{align}
The implementation diagonalizes the inertia and damping, with hydrostatic restoring loads and one representative Airy wave component driven by the archived significant height $H_s$, peak period, and direction. Wave phase is simulated. The command $a=(\delta_r,\delta_f)$ comprises rudder and wingsail flap angles. The propagation state appends the wave phase and actual flap position to the 12 pose and velocity states. A separate Python implementation of the plant advances the state using semi-implicit steps of up to 0.05\,s, holding forcing over each 5\,s control interval.

Table~\ref{tab:plant} lists design inputs and modeling choices. The wing uses a direct lift approximation, and the rudder remains immersed. Added inertia and damping are engineering estimates. We used one representative wave and omitted radiation memory, diffraction, and slamming. Calibration refers to simulated load matching. We had no full-scale response measurements.

\begin{table}[tbp]
\centering
\caption{Nominal I-BOAT inputs. The geometry is derived from the hull design. The last three rows depend on the assumed mass distribution or numerical model.}
\label{tab:plant}
\small
\begin{tabularx}{\linewidth}{@{}Xll@{}}
\toprule
Quantity & Value & Basis\\
\midrule
Overall length / waterline length & 2.628 / 2.422 m & Hull geometry\\
Total draft / maximum beam & 1.035 / 0.670 m & Hull geometry\\
Mass / wing area & 52.2 kg / 1.203 m$^2$ & Design inputs\\
Transverse metacentric height & 0.257 m & Hydrostatics\\
Effective roll inertia & 19.56 kg m$^2$ & Estimated added inertia\\
Roll stiffness / damping ratio & 131.78 N m rad$^{-1}$ / 0.23 & Linear roll model\\
\bottomrule
\end{tabularx}
\end{table}

The controller uses a separate compiled physical predictor. Three fixed dissipative loads act in surge, sway and yaw and scale the nominal damping bases by $0.35$, $0.40$ and $0.50$, respectively. These coefficients were fitted from paired simulated load labels on training data. The nominal executed case uses the corresponding $1.35$, $1.40$ and $1.50$ resistance multipliers directly in the plant. Mismatch cases perturb that plant while retaining the calibrated prediction. Both the calibrated comparison and the augmented controller use this physical prediction for trajectories and constraints. CasADi provides the compiled four-stage, 20\,s single-shooting rollout with IPOPT and exact Hessians \citep{andersson2019,wachter2006}. Given a guide anchor $o$ and unit direction $d$, the command is held for all four prediction stages, with only the first 5\,s executed. Writing $X_k$ for predicted horizontal position and $e_k=\det(d,X_k-o)$ for cross-track error, the physical objective is
\begin{equation}
\begin{aligned}
J_{\mathrm{phys}}(a)={}&0.03\|a/a_{\max}\|_2^2+0.08\|(a-a_-)/s_a\|_2^2\\
&+\sum_{k=1}^{4}\Bigl[
(e_k/20\,\mathrm{m})^2+2\{1-\cos(\psi_k-\arg d)\}\\
&\qquad -0.5\,d^\mathsf{T}(X_k-X_{k-1})
+2\Bigl([|\phi_k|-10^\circ]_+/10^\circ\Bigr)^2\Bigr].
\end{aligned}
\label{eq:physical-cost}
\end{equation}
Division in the command terms is component-wise, $[\cdot]_+$ denotes the positive part and $a_{\max}=(15^\circ,15^\circ)$. The $-15^\circ$ to $15^\circ$ command limits intersect the one-cycle increments $s_a=(7.5^\circ,5^\circ)$ about the preceding rudder command and actual flap position $a_-$. Predicted roll and pitch are bounded by $60^\circ$ in absolute value at shooting nodes.

\paragraph{Numerical checks}
We solved for steady sailing with fixed flap magnitude on both tacks, then held the equilibrium commands for 180\,s. We compared the free roll response from $2^\circ$ heel with the linear damped period and halved the integration step from 50 to 3.125\,ms. Four wave phases supplied forced 20\,s maneuvers at identical command times. Supplement S7 gives the conditions, residual checks and error definitions.

\paragraph{Waypoint guidance}
The common physical guide generates the reference from a nominal current- and wave-aware polar. It evaluates 22 headings on both sides of the forecast wind, with a virtual heading trial lasting 180\,s and average ground velocity estimated over its final 90\,s. The guide searches for a nonnegative-duration two-heading combination that closes on the next waypoint. It applies a 90\,s tack dwell during ordinary operation while the current course remains chart-safe. It also uses a cross-track corridor and refreshes the polar every 300\,s or after an $8^\circ$ wind rotation. If the two-heading search fails, the guide selects a heading with near-maximal projected velocity among eligible options. A slow velocity-bias observer incorporates recent ground motion. Additional recovery branches protect the chart and marine-data coverage. The prediction screen uses GEBCO depth and checks each cell a prediction segment crosses. The plant terminates the mission if, during execution, the predicted depth drops below 2\,m.

\subsection{Causal latent forecast and training}
\label{sec:latent-forecast}

\begin{figure}[tbp]
\centering
\includegraphics[width=0.88\linewidth]{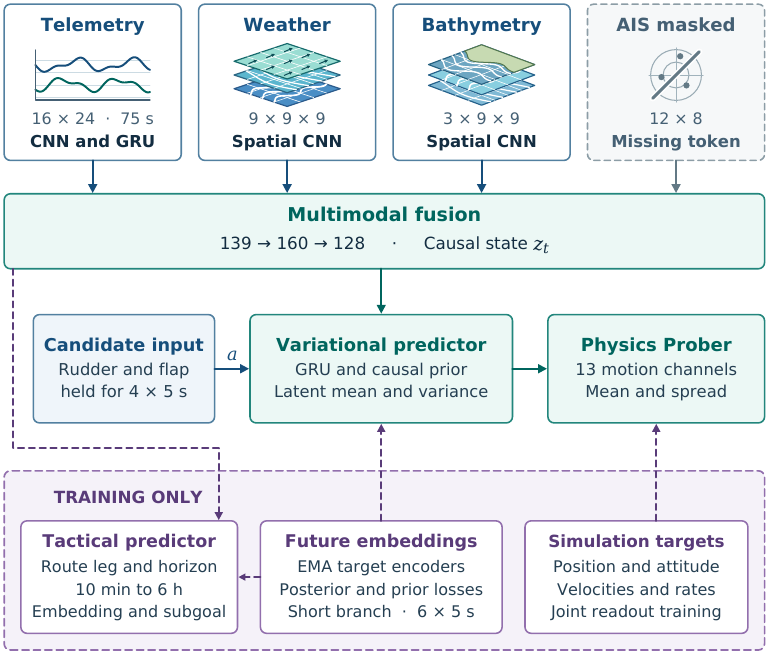}
\caption{SAIL-JEPA during control (solid arrows) and training (dashed arrows). The action-conditioned prior and Physics Prober supply four forecasts at 5\,s intervals. Future embeddings, simulator targets and the tactical branch supervise training. The AIS input is masked.}
\label{fig:sailjepa-model}
\end{figure}

SAIL-JEPA learns two predictions from the same observation. The short branch forecasts vessel motion conditional on an action sequence. The upper branch predicts a route-conditioned embedding and subgoal over 10\,min to 6\,h. Both branches share a causal multimodal encoder and learn from future observation embeddings supplied by moving-average target encoders, following the joint-embedding principle of I-JEPA \citep{assran2023}. Figure~\ref{fig:sailjepa-model} separates the training signals from the path used for control. In the evaluated controller, the network weights stay fixed throughout the mission. Every 5\,s, the new observation updates the latent state. Only the short branch and physical decoder supply forecasts for command selection.

\paragraph{Observation packet and encoder}
The packet at time $t$ combines a telemetry history, two vessel-centered spatial patches and an optional set of AIS contacts (Table~\ref{tab:sailjepa-inputs}). The 16 telemetry rows end at $t$ and span 75\,s at the 5\,s control cadence. Each row has the 13 motion quantities defined below: three finite differences of body velocity, logarithmically scaled depth, apparent-wind speed divided by 15\,m/s, the sine and cosine of apparent-wind angle, speed through water and over ground, and the preceding rudder command and actual flap position, both divided by $15^\circ$. Horizontal motion is referenced to the current boat position. The v1 packet includes simulator heave and vertical body velocity without measurement error, including in the sensor perturbations. The physical rollout additionally receives wave phase. Each weather patch uses the latest archived field valid at or before $t$, interpolated only in space. The point forcing for guidance and physical prediction is interpolated between archived times, and the plant perturbation acts on that forcing. Thus the history is causal in replay time, but the experiment does not establish when the gridded fields were available on board.

\begin{table}[tbp]
\centering
\caption{Input tensors for one SAIL-JEPA observation. Map dimensions are channel $\times$ row $\times$ column. Model inputs use the units and scales given in the text.}
\label{tab:sailjepa-inputs}
\begin{tabularx}{\linewidth}{@{}llX@{}}
\toprule
Input & Shape & Contents \\
\midrule
Telemetry & $16\times 24$ & Causal motion, depth, apparent wind, speeds and actuator history. \\
Weather & $9\times9\times9$ & Stacked east and north wind, east and north surface current, significant wave height, peak wave period, east and north wave-direction components, and a per-cell field-availability channel. Cell spacing is 5\,km. \\
Bathymetry & $3\times9\times9$ & Signed logarithmic depth, distance to sampled land, and an unsafe-cell indicator. Cell spacing is 250\,m. \\
AIS & $12\times8$ & Up to 12 nearest contacts within 15\,km. Features encode relative position and velocity, closest approach and its signed time, range, and motion validity. A contact mask excludes padding. This modality is masked during evaluation. \\
\bottomrule
\end{tabularx}
\end{table}

Invalid weather values are zero-filled and flagged. S7 gives the channel scales and masks. Chart features in the encoder are separate from the deterministic checks on predicted paths.

A left-padded temporal convolution with kernel width three feeds a 48-unit GRU \citep{chung2014empirical} to produce the telemetry features. Independent two-layer CNNs encode the weather and bathymetry stacks, each using $2\times2$ adaptive pooling and a 32-output readout. A masked four-head attention layer pools the optional AIS set into 24 features. Learned missing-modality vectors replace unavailable map or AIS features. The four encodings and three modality availability indicators are concatenated and passed through a GELU \citep{hendrycks2016gaussian} multilayer perceptron of widths $139\!\to\!160\!\to\!128$, giving the 128-component latent vector $z_t$.

\paragraph{Conditional variational prediction}
A GRU initialized from $z_t$ consumes the action prefix $(a_t,\ldots,a_{t+k-1})$, with rudder and flap angles each divided by $15^\circ$. Write $r_k$ for its output at step $k$. The short head predicts six successive 5\,s steps during training. The conditional prior and posterior are inspired by Var-JEPA \citep{gogl2026varjepa}. In this implementation, the likelihood is defined over EMA target embeddings and is combined with a prior predictive likelihood and the supervised losses described below. At each step, the causal prior and the conditional likelihood of the future target embedding $z^*_{t+k}$ are
\begin{align}
p(h_k\mid r_k) &= \mathcal N\bigl(m_k,\operatorname{diag}(s_k^2)\bigr),\\
p(z^*_{t+k}\mid z_t,r_k,h_k) &= \mathcal N\bigl(b_k+g_k\odot h_k,\operatorname{diag}(\sigma_k^2)\bigr),
\end{align}
where $h_k$ is a 128-component latent variation vector and $\odot$ denotes element-wise multiplication. The Gaussian parameters and gain are predicted from $r_k$, with $b_k=z_t+\widetilde b(r_k)$ retaining a direct connection to the current embedding. The fitted checkpoint bounds the elementary Gaussian scales between 0.08 and 2.0. Conditioning on the observed context and the candidate prefix, the affine, diagonal form gives the exact per-step prior predictive marginal
\begin{equation}
\hat z_{t+k}\sim \mathcal N\!\left(b_k+g_k\odot m_k,
\operatorname{diag}\bigl(\sigma_k^2+(g_k\odot s_k)^2\bigr)\right).
\label{eq:gaussian}
\end{equation}
At training time a diagonal posterior $q(h_k\mid r_k,z^*_{t+k})$ additionally receives a stop-gradient embedding of the future packet. An exponential moving average (EMA) of the online encoder generates that target. The reconstruction term is the analytic posterior expectation of the negative conditional log likelihood. The loss also includes the posterior-to-prior Kullback--Leibler divergence and the negative log likelihood under Eq.~\eqref{eq:gaussian}. Both target encoders are updated after each optimizer step with decay 0.99. The deployed short head evaluates the moments in Eq.~\eqref{eq:gaussian} at four 5\,s steps for each held rudder/flap candidate, using the causal prior.

\paragraph{Hierarchical targets and physical readout}
Following H-JEPA's use of predictive latent states at different time scales \citep{zhang2026hjepa}, the upper branch maps $z_t$ to an abstract embedding $A(z_t)$. Its residual predictor receives $A(z_t)$, the six features of the active route leg and a scalar log-scaled horizon $K\in[600,21600]$\,s. Route features comprise relative displacement to the next waypoint, the unit leg direction, signed cross-track displacement and clipped fractional progress along the leg. The predicted abstract embedding is matched to the EMA upper encoder applied to the future target embedding. A decoder also predicts a five-component subgoal consisting of context-relative north and east displacement scaled by 1\,km, sine and cosine of heading, and speed over ground. The future packets used by the short head share the horizontal origin of the current context. The long-horizon target packet is recentered on its future position. Requested training horizons are sampled on a logarithmic scale and shortened when necessary to stay within the same archived episode. This branch supplies auxiliary targets from demonstrated trajectories. In the v1 experiments, the common marine guide generates the reference.

SkyJEPA motivates reading physical quantities from a predictive latent state \citep{rao2026skyjepa}. In SAIL-JEPA, the physical readout $\mathcal P$ is a one-hidden-layer multilayer perceptron with 96 tanh units. It is jointly trained with the latent model on the current embedding and the prior predictive means. Its 13 simulator targets are north and east displacements scaled by 32\,m, heave, roll, pitch, sine and cosine of yaw, and the six body velocities and angular rates. The learned input excludes wave phase. With latent mean $\mu_k$ and covariance $\Sigma_k$ from Eq.~\eqref{eq:gaussian}, the point forecast is $\mathcal P(\mu_k)$ and its first-order marginal variances are
\begin{equation}
\widehat{\mathrm{Var}}(y_{t+k})=\operatorname{diag}\!\left(J_{\mathcal P}(\mu_k)\Sigma_k J_{\mathcal P}(\mu_k)^\mathsf{T}\right),
\label{eq:physical-readout-variance}
\end{equation}
where $J_{\mathcal P}$ is the readout Jacobian. This first-order dispersion enters the score as a soft objective term. The physical rollout and deterministic checks supply the constraints. Empirical interval coverage is reported with the forecast results.

\paragraph{Objective and checkpoint selection}
The base objective weights analytic expected reconstruction of the target embedding by 1, posterior-to-prior KL by 0.10, and prior predictive negative log likelihood by 0.25. It adds current and future smooth-$L_1$ physical errors with weight 3 each, upper embedding squared error with weight 1 and smooth-$L_1$ subgoal loss with weight 3 \citep{girshick2015fast}. Following VICReg \citep{bardes2022vicreg}, the objective also uses a variance-floor penalty and an off-diagonal covariance penalty. Their weights are 8 and 0.04, respectively, and each is averaged over the online lower and upper representations. Time-dependent and tactical losses respect the available target masks.

The starting checkpoint was selected at update 200 from a 1,000-update budget. Its fitting set comprised 1,280 windows on five simulated teacher routes, consisting of two Naples tracks, two Otranto tracks and the offshore training star. A distinct offshore star supplied 256 validation windows and a third star supplied 256 offline test windows. The teacher trajectories are simulated using archived marine forcing, and contain no real-vessel measurements.

For fine-tuning, the 16-leg training star provided the common geometric template. Each dated pair branches from the same 75\,s simulated context with a reference and a perturbed rudder/flap sequence, under the same archive fields and timestamps sampled at each branch's executed position. With 12 training dates, three validation dates and three test dates, the split contains 2,304, 384 and 384 local examples, respectively. Date groups and source blocks are disjoint within this augmentation dataset. Its test dates are 26 November, 1 December and 6 December 2026 UTC. Dated windows supply only 5--30\,s supervision. Archived complete-star windows take half of every minibatch and supply the tactical labels.

Fine-tuning used AdamW for 600 updates with a channel-weighted robust loss on physical readouts. We selected the standard multi-day arm at update 400 using archived and dated validation windows. S7 reports training scales and selection weights. Eleven of 17 mission plans had identifiers outside fitting and selection. We examine their geometric overlap separately.

\subsection{From SAIL-JEPA forecasts to the NMPC objective}
\label{sec:cost-augmentation}

\paragraph{Scoring a candidate command}
At each eligible cycle we encode the observation once and evaluate the screened commands in a single batch. Each candidate $a$ is held for four 5\,s steps. The network predicts motion and dispersion. The scoring weights are fixed by design. Let $P$ denote the 20\,s displacement from the physical readout projected onto $d$. Let $B$ and $S$ denote the root-mean-square values over the four stages and three channels of the normalized heave, roll and pitch means and standard deviations, respectively. The scales are $0.5$\,m, $10^\circ$ and $3^\circ$. With $h=18^\circ$, define $R_k=(\mu_{\phi,k}^2+\sigma_{\phi,k}^2)/h^2$ and $Q_k=(\mu_{p,k}^2+\sigma_{p,k}^2)/(h/\mathrm{s})^2$. The roll feature is $E=\tfrac14\sum_k\mathbf 1_{R_k>1}(R_k-1+Q_k)$. The efficiency feature $U$ averages predicted horizontal through-water speed divided by predicted apparent-wind speed, using local air motion inferred from current onboard apparent-wind telemetry and a $0.5$\,m/s denominator floor. The fitted score is
\begin{equation}
f(a)=-0.5 P+0.04 B+0.10 S+0.08 E-0.25 U .
\label{eq:learned-score}
\end{equation}
Lower scores favor projected progress and through-water efficiency. Dispersion enters as a soft penalty. The physical model supplies the trajectories used for attitude and chart checks.

\paragraph{Fitting the local correction}
Nine candidate commands are the Cartesian product of both reachable endpoints and an interior point for each actuator. The preceding rudder command and actual flap position supply the interior point after clipping their normalized coordinates to $[-0.65,0.65]$. In water shallower than 15\,m, within 200\,m of the coast or during coastal recovery, a chart-checked physical command supplies the interior reference and the grid spans half of the usual range around it, subject to the actuator bounds. If this design fails the rank test, the span is reduced to one quarter of the usual range before screening again.

Let $a_{\mathrm{lo}}$ and $a_{\mathrm{hi}}$ denote the lower and upper command bounds of the chosen box, $a_c=(a_{\mathrm{hi}}+a_{\mathrm{lo}})/2$ its center and $W=\operatorname{diag}((a_{\mathrm{hi}}-a_{\mathrm{lo}})/2)$ its diagonal matrix of half-widths. The fit uses $q=W^{-1}(a-a_c)\in[-1,1]^2$. This normalization accounts for the different reachable ranges of the actuators. The neural predictor uses the fixed $15^\circ$ scaling in Section~\ref{sec:latent-forecast}. For the commands that pass the physical checks, we fit the quadratic
\begin{equation}
\ell(q)=\beta_0+\beta_1q_1+\beta_2q_2+\beta_3q_1^2+\beta_4q_1q_2+\beta_5q_2^2 .
\label{eq:surrogate}
\end{equation}
With $\bar f$ the mean score across accepted samples, we solve
\[
\min_{\boldsymbol\beta}\ \sum_i\big[\ell(q_i)-(f(a_i)-\bar f)\big]^2
   +0.015\,(2\beta_5)^2 .
\]
The penalty regularizes the pure flap curvature. We require six linearly independent rows of the quadratic design matrix. We project the fitted Hessian onto the positive semidefinite cone by replacing negative eigenvalues with zero. After projection, the root-mean-square residual, with its mean removed, must be at most 0.02. We then set $\beta_0=0$ and rescale the remaining coefficients together if their absolute sum exceeds 0.12. We reject nonfinite forecasts and flat fits. The coefficient cap is a design limit on local influence. Supplement S7 varies it retrospectively while keeping the screened commands and fit decisions fixed.

\paragraph{Interface with the solver}
For an accepted fit, let $b=(\beta_1,\beta_2)^\mathsf{T}$ and let $H$ denote the projected and rescaled Hessian. Before heel trim, the solver uses
\begin{equation}
\begin{aligned}
J_j(a)&=J_{\mathrm{phys}}(a)+j\,\ell(q),\qquad j\in\{0,1\},\\
\ell(q)&=b^\mathsf{T}q+\tfrac12 q^\mathsf{T}Hq,\qquad
H=\begin{pmatrix}2\beta_3&\beta_4\\ \beta_4&2\beta_5\end{pmatrix}\succeq 0 .
\end{aligned}
\label{eq:cost-interface}
\end{equation}
The complete controller uses $j=1$. The factorial experiment sets $j=0$ by passing six zero coefficients after all fit checks. This preserves the eligible command box, forecast computation and solver policy at a given state. If the fit is unavailable or fails a check, the controller instead returns to calibrated physical optimization with a chart-screened grid fallback. This also applies during history warm-up, when required maps are missing or when recovery guards veto the forecast. A stale coverage flag can be ignored once the vessel is at least 500\,m inside valid forcing coverage. Active coverage recovery still vetoes the forecast.

The six coefficients, center and half-widths remain fixed for one solve. In the original actuator coordinates, the correction contributes
\begin{equation}
\begin{aligned}
\nabla_a(j\ell)&=jW^{-\mathsf{T}}(b+Hq),\\
\nabla_a^2(j\ell)&=jW^{-\mathsf{T}}HW^{-1}.
\end{aligned}
\label{eq:cost-derivatives}
\end{equation}
CasADi differentiates the polynomial and the physical rollout for IPOPT without evaluating the network inside the solve. The projection makes the correction convex. The full NMPC problem can remain nonconvex.

Each monomial in Eq.~\eqref{eq:surrogate} has magnitude at most one on the normalized box. For any two commands in that box,
\begin{equation}
|\ell(q)|\leq\|\boldsymbol\beta\|_1\leq 0.12,\qquad
|\ell(q)-\ell(q')|\leq 0.24 .
\label{eq:preference-bound}
\end{equation}
Consider two feasible commands $a$ and $a'$ in the same box, with $\Delta J_{\mathrm{phys}}=J_{\mathrm{phys}}(a')-J_{\mathrm{phys}}(a)>0$. With $j=1$ the augmented objective prefers $a'$ precisely when
\begin{equation}
0<\Delta J_{\mathrm{phys}}<\ell(q)-\ell(q')\leq 0.24 .
\label{eq:reversal}
\end{equation}
The last inequality gives a necessary condition that can be checked before interpreting a change of command. A gap of 0.24 can at most become a tie. The result holds within a single fit before trim. It guarantees neither global optimality of the numerical solve nor stability or a bound on the distance between closed-loop trajectories.

\paragraph{Verification and heel trim}
For an accepted fit the best feasible grid command initializes an exact-Hessian solve capped at 20 iterations, including when $j=0$. Warm-up, recovery, missing inputs and rejected fits can invoke a separate physical solve capped at 40 iterations. That solve can also provide the reference for a narrower adaptive grid. IPOPT enforces actuator bounds and predicted attitude limits. The controller checks chart clearance separately and recomputes the trial trajectory from the measured state. A converged trial must pass these checks and match or improve the grid cost within $10^{-6}$. A trial stopped at the iteration limit must pass verification with a recomputed cost no higher than the grid alternative, including any local grid refinement. Otherwise the verified grid supplies the command. The solver status and the executed fallback are logged separately.

The post-solve heel trim requires an active forecast branch and clear recovery guards. It fixes the selected rudder and screens up to five alternative flap settings in the intersection of the reachable interval and the fit box when the physical rollout predicts peak heel above $10^\circ$. A candidate must decrease both projected peak heel and squared heel excess while retaining at least 95\% of positive projected forward progress. When the original projected progress is nonpositive the candidate must preserve or improve it. Selection prioritizes peak heel, followed by heel excess, physical cost and the magnitude of the flap change. A compiled rescore checks finite cost and path agreement with the trim rollout. This last step implements a physical heel criterion and can change the objective value of the executed command.

\subsection{Closed-loop waypoint navigation}
\label{sec:closed-loop}

Figure~\ref{fig:architecture} follows a single cycle of the mission runner. At time $t$ the runner samples archived wind, current and waves at the boat's position and constructs the simulated onboard measurements. The common guidance layer takes the measured state, archived forcing and the active ordered GPX leg to choose a local course. It supplies the anchor $o_t$ and direction $d_t$ for the physical objective. This layer decides when to change tack and enforces the coastal and coverage recovery logic. The controller builds the neural input by appending the current sensor row with the preceding applied rudder command and actual flap position to its history. The first 75\,s use physical control as the history fills. The current weather and chart patches provide spatial context for the updated history.

The augmented branch first screens the candidate grid with the calibrated Fossen model and the chart and attitude checks. It uses the encoded history to score the feasible rudder and flap alternatives under a 20\,s held-command forecast. The fit and recovery checks in Section~\ref{sec:cost-augmentation} determine whether the six fitted coefficients enter the current optimization. After the solve and any allowed heel trim, the runner checks the actual command for finite values, angle limits, and one-cycle slew. It then applies the command for one interval $\Delta=5\,\mathrm{s}$. For executed state $x_t$, applied command $a_t$ and plant forcing $w_t^{\mathrm{plant}}$, the independent simulator advances
\begin{equation}
x_{t+\Delta}=\Phi_{\Delta}^{\mathrm{plant}}(x_t,a_t;w_t^{\mathrm{plant}}).
\label{eq:closed-loop-plant}
\end{equation}
The plant integrates at up to 0.05\,s per substep and checks depth at each substep. After a safe full interval, the runner tests the endpoint against the 40\,m radius of the active waypoint and advances the route index when it reaches that waypoint. The next cycle uses the resulting boat state, the applied command and the next archive sample. It builds a new latent context with the fixed checkpoint and solves again. Thus different commands can change both waypoint progression and the histories used by subsequent forecasts.

In the wind mismatch cases, the plant and simulated apparent-wind telemetry reflect the perturbed local wind. The spatial archive, common guide and physical predictor continue to use the archived fields. In the sensor cases the controller receives the delayed and noisy through-water speed, and the learned branch also receives delayed apparent-wind signals with an angular bias. The history therefore carries recent responses of the perturbed plant under its actual commands. The prediction parameters remain fixed throughout the mission.

\subsection{Mission design and outcome measures}
\label{sec:experimental-design}

Each of 17 routes is paired by launch state, GPX, archived departure time, plant condition, forcing archive, and arrival radius. Missions start at 00:00 UTC on 19 November 2026 using archived GFS wind, Copernicus wave and surface-current fields, and GEBCO bathymetry. Surface currents use the MED-PHY archive, with the frozen SMOC substitution for Taranto. The 340-case matrix combines two controllers, 17 routes and ten plant or sensing conditions. These comprise nominal, hydrodynamic ($+20\%$ quadratic surge and $+15\%$ quadratic sway), two stability cases (roll damping and metacentric height $\pm15\%$), two aerodynamic cases (lift scaled to $85\%$ with flap offsets of $\pm3^\circ$), two sensor cases (apparent-wind angle offsets of $\pm5^\circ$, bounded $0.15$\,m/s water-speed noise, and $0.8$\,s delay), and two wind cases (speed scaled to $80\%$ or $120\%$, with matching signed wind-from rotations of $-15^\circ$ or $+15^\circ$). The hydrodynamic surge increment is added as a quadratic term where the resistance table is active. The wind cases perturb the plant's local wind while guidance and shooting retain the archived map. Simulated apparent-wind telemetry reflects the plant's local wind. In this matrix, the SAIL-JEPA controller uses the learned objective, verified capped-iterate policy and physical trim as a package.

The calibrated baseline allows up to 40 IPOPT iterations and requires successful solver termination to accept a trial. The augmented branch uses the 20-iteration policy with verified acceptance at the limit described in Section~\ref{sec:cost-augmentation}. The timing comparison between complete controllers therefore includes the change in solver policy.

The $2\times2$ ablation uses the weaker rotated wind condition on the same 17 routes. Its factors are the correction switch $j$ in Eq.~\eqref{eq:cost-interface} and physical trim switch $t\in\{0,1\}$. Zeroing occurs at numerical parameter packing after the forecast and fit gates, including the trim rescore. This keeps the provisional fit and numerical policy intact under both objective settings. We reused the two cost-on treatments from the earlier trim comparison. To isolate the correction, we required identical initial commands and matching forecasts through the first command difference within each trim setting. For a route-level endpoint $Y$, the interaction is $(Y_{11}-Y_{10})-(Y_{01}-Y_{00})$, where the first index denotes cost and the second denotes trim.

We counted ordered waypoint arrivals at safe 5\,s endpoints and retained every failure and timeout in the completion rate. We compared passage times between complete systems only when both arrived. Factorial interactions in travel time use the common routes completed in all four cells, while within-trim objective contrasts can use their own joint-completion sets. Realized roll is evaluated on the common elapsed window for each route, ending at the earliest termination among the compared cells. Peak is the largest sampled absolute roll. Root-mean-square (RMS) roll, time above $10^\circ$ and integrated excess $\int[|\phi|-10^\circ]_+\,dt$ use piecewise-linear interpolation between the 5\,s signed-roll samples. Squared roll is pooled by elapsed duration before taking the square root. Runtime measures host wall time after the initial archive and sensor query and before plant integration. It includes guidance, neural input construction, command selection and the final actuator checks.

For \texttt{costiera} and Corfu North we adjusted the planned routes to stay at least 500\,m from GEBCO cells shallower than 5\,m. The closest planned approach was 582\,m on both routes. Each controller followed the same revised plan. During navigation, the chart screen and the plant stop threshold applied to the actual trajectory.

For Corfu North we resolved range closure into current and through-water components along the instantaneous line of sight. Supplements S1 and S7 describe the local heading tests and the observed drift.

\subsection{Matched training and command-ranking experiments}
\label{sec:matched-ranking}

\paragraph{Supervised control}
We trained three new pairs of networks from scratch (seeds 42--44). Within each pair, the initial weights, ordered minibatches, inputs, action-conditioned recurrent predictor, physical readout and subgoal targets were identical. The supervised arm used only the physical and subgoal losses. It omitted future embedding targets, moving-average updates, the posterior, latent likelihoods, KL and representation regularization. The short forecast path stored 291,757 parameters in both arms. The training-only posterior accounts for the difference between 445,938 and 380,018 trainable parameters.

Both arms used 1,000 AdamW updates on the five teacher routes and 600 after resetting the optimizer for multiday training. Learning rates were $3\times10^{-4}$ and $10^{-4}$. Each second-stage batch included 16 archive windows and eight dated maneuver pairs. We retained the robust physical loss in Section~\ref{sec:latent-forecast} and omitted the optional contrast loss. At update one and every 100 updates we evaluated both arms with the same physical and subgoal validation criterion, using only the archive in stage one. We set all forecast standard deviations in Eq.~\eqref{eq:learned-score} to zero for both refits. This compares the combined latent training losses. The original mission checkpoint used its original selection protocol and retained dispersion.

\paragraph{Branching from a common state}
We sampled eight time strata per calibrated NMPC trace on all 17 routes under nominal, weak-wind and hydrodynamic conditions. We chose the eligible index nearest each stratum midpoint without consulting neural scores or branch outcomes. Four indices shifted for coverage on Taranto. We reconstructed the causal history and checked that the recorded action reproduced the next state. For each of 408 states we froze the guide and branched the plant from the same state and wave phase under every screened command. We held the command for 20\,s, updating forcing at the branch position every 5\,s. There was no intervening trim or replanning.

Let $L(a)$ denote Eq.~\eqref{eq:physical-cost} evaluated on the four executed plant endpoints with the original actuator penalties. For grid $G$ and score $J$, we measure the fraction of unordered pairs ranked consistently with $L$ and the regret
\[
  L(\hat a)-\min_{a\in G} L(a),\qquad \hat a\in\arg\min_{a\in G} J(a).
\]
We omit realized ties and award half credit for predicted ties (tolerance $10^{-6}$). We also report the proportion of choices attaining the realized minimum within that tolerance. All methods use the same local box. A failed fit in this diagnostic contributes zero on that box. We separately run the 20-iteration solver with its verified grid fallback and execute the selected continuous command for the same 20\,s, recording projected progress and peak absolute roll at native substeps.

We average seeds within state, then weight states, conditions and routes equally. Ranges for paired differences are the 2.5th and 97.5th percentiles over 10,000 resamples of the 17 route blocks. They describe sensitivity to route composition under shared forcing.

\subsection{Matched closed-loop comparison on 16 routes}
\label{sec:matched-closed}

We crossed 16 routes with three departures at 00:00 UTC on 26 November, 1 December and 6 December 2026 and three conditions (nominal, weaker rotated wind and increased hydrodynamic damping). Each of the 144 cases has one physical reference, three JEPA refits and three supervised refits. The physical reference zeros the original fitted correction after screening. The refits use their own forecast means and the same acceptance rules. All seven runs use the same two-branch solver policy, chart checks, guidance and forcing for their case. The physical reference still evaluates the original checkpoint's gate before zeroing the cost. The refits can pass that gate at different rates. Physical trim and AIS are disabled. The seven runs share the first 75\,s of commands. The comparison includes the 63 earlier Small Route trials once. A separate nominal departure on 19 November contributes 112 runs and overlaps training. Thus the study has $7(144+16)=1{,}120$ executions.

We excluded Corfu North from all arms of this comparison after the original study began because of the computational cost of its long passages. It remains in the 17-route comparisons. We extended the forcing record for interrupted missions and accepted a repeat only if it reproduced the entire previously observed trajectory. Supplement S5 gives the procedure and sensitivity to the one case that required a second calculation.

For case $i$ and method $m$, let $\overline T_{im}$ denote the mean passage time over the three training seeds, or the single reference time for physics. We compare times only over cases $\mathcal C$ in which all seven executions arrived. For reference $b$ we report
\begin{equation}
D_{m,b}=100\left(\frac{\sum_{i\in\mathcal C}\overline T_{im}}
{\sum_{i\in\mathcal C}\overline T_{ib}}-1\right)\%.
\label{eq:pooled}
\end{equation}
Completion and waypoint fractions include every execution. For roll we use native 0.05\,s intervals up to the earliest termination in each case, including incomplete cases. We average squared roll over seeds and pool by elapsed time before taking the square root. Peak roll is the maximum over the available seeds. The earlier 17-route studies use 5\,s logging. We keep the two measurement rates separate.

We assessed sensitivity post hoc by omitting one route at a time and by drawing 100,000 paired samples of 16 whole routes with replacement. Each route retains its departures, conditions and seeds. We recomputed Eq.~\eqref{eq:pooled} with the draw counts as weights. We also removed the five fitting routes and the validation star, then excluded any remaining plan whose complete ordered GPX sequence matched an initial segment of an excluded plan. Shared meteorological fields, overlapping voyages and the reuse of the physical reference preclude interpreting training seeds as independent environmental replicates.

\subsection{Paired traffic replay with a common AIS guard}
\label{sec:ais-replay}

Both controllers receive identical AIS reports and share a deterministic guard. Every 5\,s it projects the latest received positions at reported velocities. For vessel length $L$, beam $B$, report age $a$ and offset $\tau$, the exclusion radius in metres is $25+\tfrac12\sqrt{L^2+B^2}+0.20(a+\tau)$. Unknown course increases envelope growth. The guard checks simultaneous piecewise-linear motion using the larger radius at each interval's end.

The guide screens headings over 60\,s. If none pass, chart guidance supplies a reference and the action screen remains active. Before commitment the guard checks candidate paths over 20\,s and previews the next 5\,s at native substeps. It can terminate the trial if no admissible command remains. The learned AIS input stays masked.

The six paired cases include Small Route without traffic, with a synthetic ferry and with three contacts (3,600\,s cap), two synthetic Otranto encounters and one recorded Naples replay (1,800\,s caps). Synthetic schedules preserve delays and dropouts. The Naples reference interpolates reported positions across gaps up to 300\,s. Supplement S3 specifies the replay dates and fixtures.

We verified that both controllers received identical reports at shared decision times. We measured ordered arrivals within 40\,m and minimum centre separation using the native simulation steps and either the synthetic target trajectories or the Naples interpolant. The minimum uses linear relative motion between scored instants wherever a contact is present at both ends. We report each trace's observed minimum and a second minimum up to the earlier terminal time. Elapsed time is labelled by completion, encounter cap, or guard termination. A veto count records rejected course, candidate or preview checks and can include multiple checks of the same decision.

We checked the implementation using paired smoke tests, frozen input fingerprints and independent reconstruction of waypoint arrivals and treatment diagnostics.

\section{Results}
\begin{figure}[tbp]
\centering
\includegraphics[width=\linewidth]{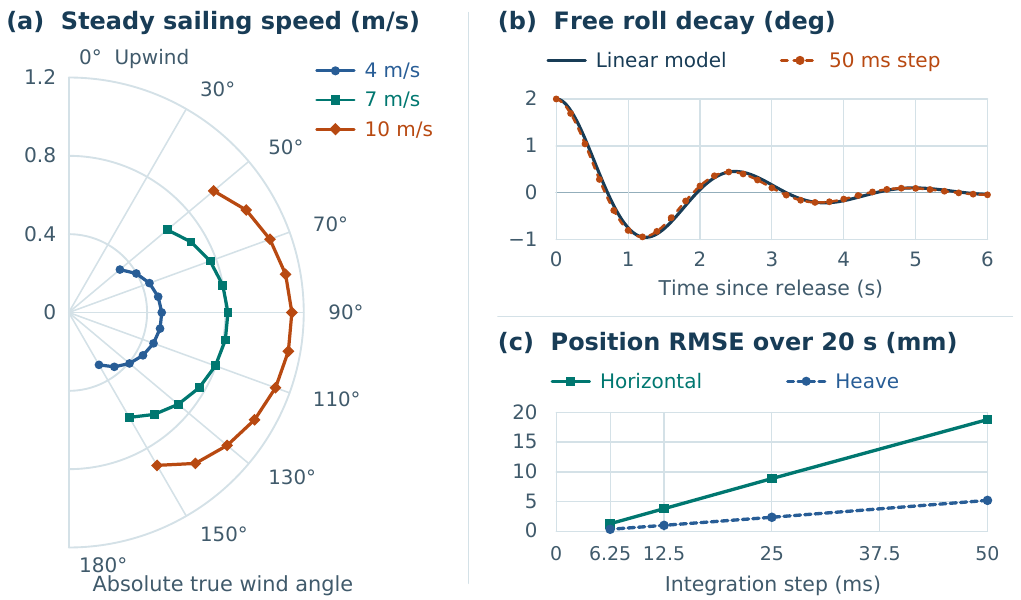}
\caption{Numerical tests of the nominal simulated vessel. Steady speeds are conditional on fixed flap magnitude and a balancing rudder. Roll decay uses a $2^\circ$ initial heel. The refinement test uses the same forcing and commands at every step size. \auditcaption}
\label{fig:verification}
\end{figure}

\paragraph{Numerical verification of the nominal plant}
All 66 steady sailing solutions satisfied the residual test. Beam-reach speeds were 0.475, 0.813 and 1.139\,m/s at wind speeds of 4, 7 and 10\,m/s. Mirrored tacks agreed within $10^{-6}$\,m/s. The free roll period was 2.450\,s at the 50\,ms mission step and 2.485\,s at 3.125\,ms, against a linear damped prediction of 2.487\,s. Across the four forced maneuvers, the 50\,ms solution differed from the finest one by 18.8\,mm horizontally, 5.2\,mm in heave, $0.023^\circ$ in roll and $0.039^\circ$ in pitch (RMS). Differences decreased at each refinement (Figure~\ref{fig:verification}). These are discretization comparisons within the same simulator.

\subsection{Multimodal motion forecasts at the control horizon}
\label{sec:forecast-results}

Table~\ref{tab:forecast-horizons} compares 384 windows from three held-out dates. At 20\,s, the selected multiday model reduced pitch root-mean-square error (RMSE) by $0.414^\circ$ relative to the starting checkpoint and by $0.060^\circ$ relative to archive-only fine-tuning. Archive-only training gave a slightly lower position error. Persistence predicted heave and roll more accurately than the selected model at 20\,s.

\begin{table}[tbp]
\centering
\caption{Motion RMSE at 20 and 30\,s (384 windows) and RMSE of differences between paired maneuvers (192 contexts). Position uses horizontal Euclidean error. Selected SAIL-JEPA is the mission checkpoint. Refits are means over three seeds, with date-specific results in S4.}
\label{tab:forecast-horizons}
\vspace{4pt}
\small
\setlength{\tabcolsep}{4pt}
\begin{tabular}{@{}lrrrr@{}}
\toprule
Predictor & Position (m) & Heave (m) & Roll ($^\circ$) & Pitch ($^\circ$)\\
\midrule
\multicolumn{5}{@{}l}{\textit{20\,s motion forecast (control horizon)}}\\
Persistence & 13.126 & 0.412 & 3.710 & 1.631\\
Before fine-tuning & 12.921 & 0.479 & 7.795 & 1.568\\
Archive-only fine-tuning & 12.818 & 0.479 & 7.406 & 1.214\\
Selected SAIL-JEPA & 12.847 & 0.479 & 7.379 & 1.154\\
JEPA refit & 12.465 & 0.480 & 7.554 & 1.302\\
Supervised refit & 5.487 & 0.470 & 5.850 & 1.212\\
\midrule
\multicolumn{5}{@{}l}{\textit{30\,s motion forecast (training horizon)}}\\
Persistence & 19.403 & 0.738 & 4.870 & 1.289\\
Before fine-tuning & 19.184 & 0.456 & 7.118 & 1.603\\
Selected SAIL-JEPA & 19.112 & 0.456 & 6.788 & 1.203\\
\midrule
\multicolumn{5}{@{}l}{\textit{20\,s difference between maneuvers}}\\
Zero difference & 4.429 & 0.145 & 4.655 & 0.692\\
Selected SAIL-JEPA & 4.432 & 0.145 & 4.632 & 0.688\\
JEPA refit & 4.435 & 0.145 & 4.634 & 0.695\\
Supervised refit & 4.458 & 0.145 & 4.248 & 0.696\\
\bottomrule
\end{tabular}
\end{table}

The calibrated reference held the initial forcing fixed and received the simulated wave phase, which was unavailable to the network. Its horizontal position RMSE was 0.0018\,m at 20\,s and 0.0048\,m at 30\,s.

\paragraph{Matched training}
At 20\,s, supervised regression achieved a position RMSE of $5.487\pm0.316$\,m compared with $12.465\pm0.497$\,m for the JEPA refits (mean and sample standard deviation over seeds). Supervision reduced position error on all three dates. The pooled roll improvement was concentrated on 26 November. For each maneuver pair we subtracted the reference forecast from the perturbed forecast and compared the difference with the simulated change. Neither refit improved on predicting zero difference in displacement. For the selected checkpoint, nominal 90\% intervals across 2,304 forecasts at 5--30\,s covered 92.1\% of latent coordinates, 4.7\% of heave values and 84.0\% of pitch values.

\subsection{Do the forecasts improve command ranking?}
\label{sec:rank-results}

All nine commands were admissible at every sampled state, including 31 states with adaptive grids. All 3,672 plant branches and 3,264 continuous selections stayed within the tested depth and attitude limits. The minimum depth was 5\,m. Table~\ref{tab:ranking} compares the combined objectives against realized physical loss.

\begin{table}[tbp]
\centering
\caption{Command ranking on 408 states. The first two metrics report concordance over 14,688 pairs and the fraction of states where the selected command attained the realized minimum. Regret is the mean excess grid loss. The final columns give mean realized loss, advance along the guide and mean peak absolute roll at native substeps after continuous optimization. Each learned row includes the physical objective.}
\label{tab:ranking}
\small
\setlength{\tabcolsep}{3.2pt}
\begin{tabular*}{\linewidth}{@{\extracolsep{\fill}}lrrrrrr@{}}
\toprule
& \multicolumn{3}{c}{Nine-command grid} & \multicolumn{3}{c}{Continuous solve}\\
\cmidrule(lr){2-4}\cmidrule(lr){5-7}
Objective & Pairs (\%) & Best (\%) & Regret & $L$ & Adv. (m) & Peak ($^\circ$)\\
\midrule
Physical only & 95.72 & 90.44 & 0.01910 & 0.60650 & 3.722 & 3.159\\
SAIL-JEPA & 94.01 & 86.27 & 0.01878 & 0.60737 & 3.723 & 3.161\\
JEPA refit & 94.32 & 88.32 & 0.01991 & 0.60779 & 3.727 & 3.159\\
Supervised refit & 90.11 & 78.76 & 0.02338 & 0.61284 & 3.744 & 3.161\\
\bottomrule
\end{tabular*}
\end{table}

\paragraph{Original correction}
Concordance fell on all 17 routes, by 1.71 percentage points on average (paired route range $[-3.14,-0.78]$). For the 5,604 pairs with physical gaps below 0.24, pooled concordance fell from 92.11\% to 87.63\%. The score in Eq.~\eqref{eq:learned-score} alone agreed with realized physical loss on 43.29\% of pairs. These criteria weight different quantities. Adding the correction changed the best grid command in 22 states, improving realized loss in two and worsening it in 20. The small mean regret reduction of 0.00031 (difference range $[-0.00350,0.00198]$) depended on a single weak-wind Naples Return state at 23,765\,s. Omitting it changed the difference to $+0.00112$. Mean realized loss after continuous optimization increased by 0.00087.

\paragraph{Joint embedding versus supervision}
With dispersion disabled in both refits, JEPA gained 4.20 percentage points of concordance over supervision (range $[3.04,5.44]$). On the 11 routes outside fitting and selection, the corresponding values were 94.47\% and 89.81\%. The mean difference in regret was $-0.00347$ (range $[-0.00734,0.00105]$) and in continuous loss it was $-0.00505$ (range $[-0.00774,-0.00179]$).

The JEPA and supervised fits passed on 1,224 and 1,127 of 1,224 state--seed combinations, respectively. In a post hoc check on the 1,127 shared acceptances, the median grid range $\max_G\ell-\min_G\ell$ was 0.053 for JEPA and 0.198 for supervision. We reduced the larger range in each pair to the smaller by multiplying its correction by their ratio. Pooled concordance changed from 94.09\% versus 89.43\% to 94.13\% versus 93.72\%. This diagnostic changed no mission commands.

\subsection{Which command preferences can the learned term reverse?}
\label{sec:authority}
The bound in Eq.~\eqref{eq:reversal} distinguishes a small physical margin from a change of decision. Of the 14,688 candidate pairs in the 408-state experiment, 5,604 had an absolute physical cost gap below 0.24. For the other 9,084 pairs the correction could not strictly reverse the physical ranking under the same fit. Using each fit's actual bound $2\|\boldsymbol\beta\|_1$ reduced the eligible set to 1,899 pairs. Only six of the 408 fits reached the 0.12 cap. The correction reversed 379 pairs in 134 states. Relative to realized loss $L$, it corrected 64 orderings and degraded 315. This net loss of 251 agreements explains the 1.71 percentage point drop in Table~\ref{tab:ranking}. A pair can reverse without either command being the grid minimum. At caps of 0.03 and 0.06, retrospective concordance was 94.42\% and 94.17\%, respectively, on the same grids. No navigation was rerun for this diagnostic (S7).

\begin{figure}[tbp]
\centering
\includegraphics[width=\linewidth]{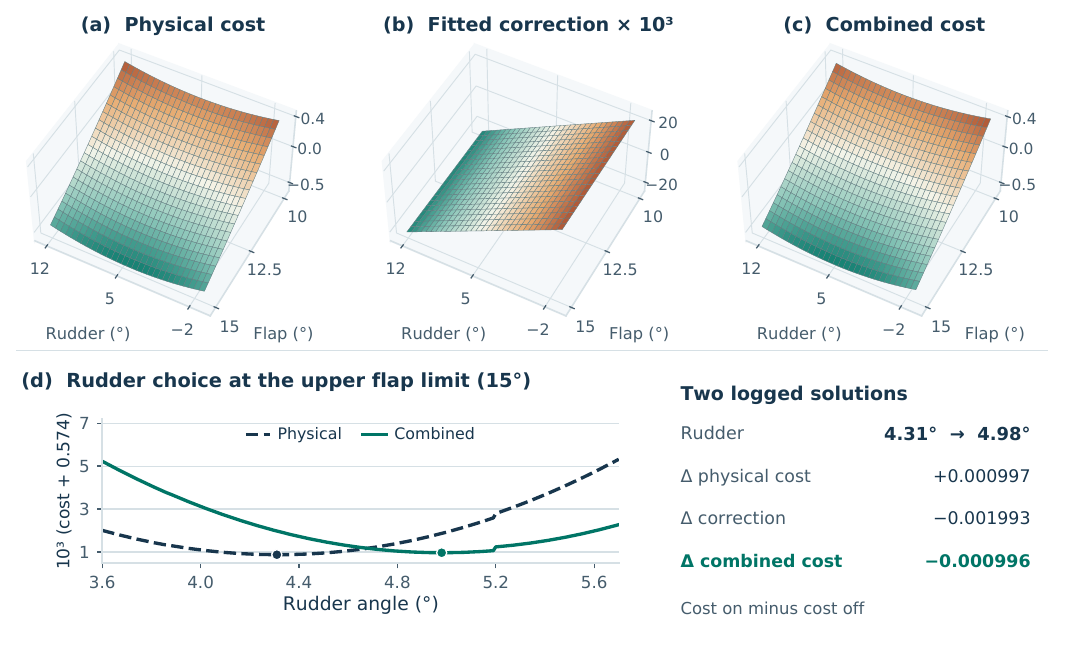}
\caption{Physical cost, fitted correction and their sum on \texttt{costiera} in weaker, rotated wind. The controller used nine commands. We replayed the same state on a $31\times21$ mesh for display. Panel (b) scales the correction by 1,000. Panel (d) samples 211 rudder angles at the $15^\circ$ flap limit. Dots mark sampled minima. The reported cost differences use the unrounded logged commands. \auditcaption}
\label{fig:cost-landscape}
\end{figure}

Figure~\ref{fig:cost-landscape} illustrates the distinction on the coastal mission described below. At 75\,s the flap was near its upper limit and the projected Hessian was zero. The change in the preferred rudder angle came from an affine term. The projected curvature therefore cannot explain this particular decision. Table~\ref{tab:costiera-choice} reports the logged costs.

\subsection{Complete systems under plant mismatch}

The complete SAIL-JEPA controller reached 1,236 of 1,240 ordered waypoint targets and completed 168 of 170 missions. Calibrated NMPC reached 1,232 of 1,240 targets and completed 166 of 170 missions. The two extra completions were Corfu North under increased hydrodynamic damping and \texttt{costiera} under the weak-wind perturbation. Both controllers reached the time cap on Corfu North under \texttt{aero\_plus} and \texttt{weather\_minus}. The comparison includes 22 previously recorded baseline missions under identical conditions.

\begin{figure}[tbp]
\centering
\includegraphics[width=\linewidth]{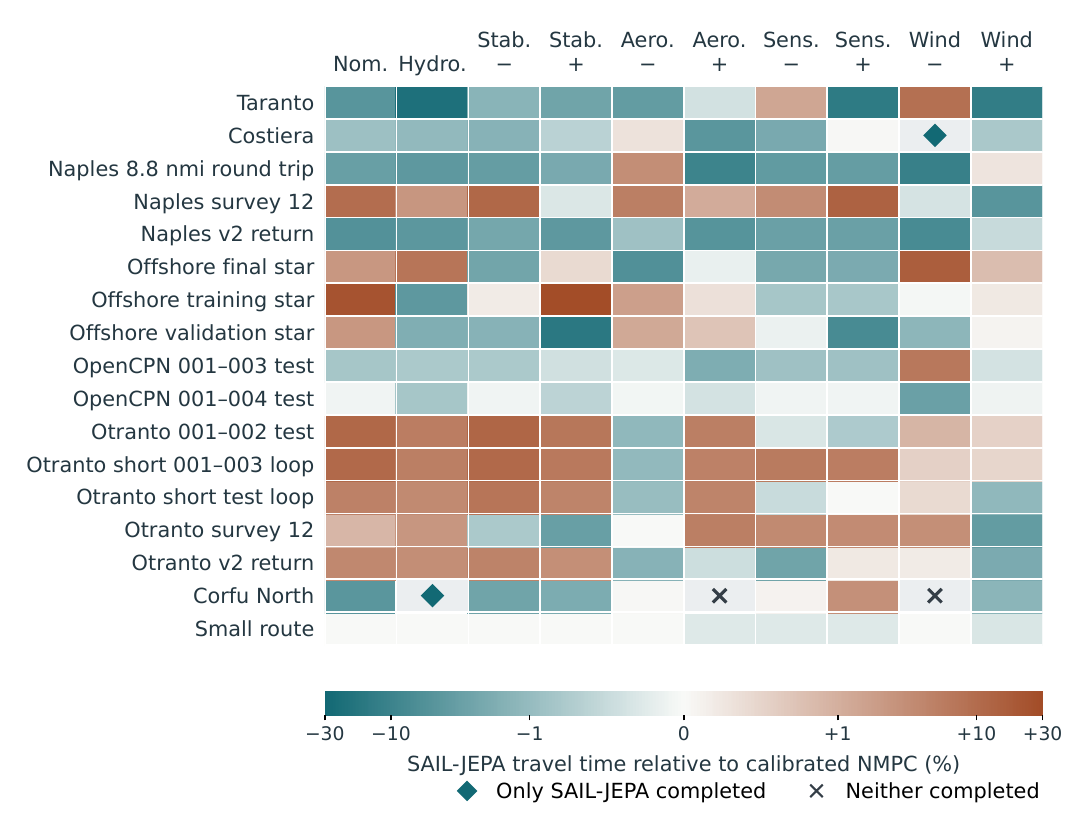}
\caption{Outcomes for 170 matched route--condition pairs from the 340 audited mission records. For joint completions, the colour gives the signed percentage difference in travel time relative to calibrated NMPC. Negative values indicate less time for SAIL-JEPA. Symbols denote incomplete pairs, for which a travel-time contrast is undefined. The symmetric logarithmic scale has a linear interval from minus one to plus one percent. \auditcaption}
\label{fig:matrix-outcomes}
\end{figure}

Across the 166 joint completions, pooled simulated travel time was 6,490.14\,h for SAIL-JEPA and 6,481.96\,h for calibrated NMPC ($+0.13\%$). Over these matched cases, the SAIL-JEPA controller was quicker in 93, tied in 7, and slower in 66. Figure~\ref{fig:matrix-outcomes} shows the paired travel-time differences and completion exceptions for every route and condition. Supplement S1 reports scenario-level totals.

The minimum recorded depths were 5\,m for SAIL-JEPA and 4\,m for calibrated NMPC. Both minima were above the 2\,m simulator stop threshold. The median of mission-level cycle-time 95th percentiles was 110.48\,ms for SAIL-JEPA and 186.24\,ms for calibrated NMPC. The respective maxima of those mission-level percentiles were 272.67 and 245.29\,ms. The guidance-and-decision stage recorded zero durations exceeding the 5\,s decision period across 10,979,182 evaluated intervals. This wall time excludes environmental I/O preceding that stage and plant integration following it.

\begin{figure}[tbp]
\centering
\includegraphics[width=\linewidth]{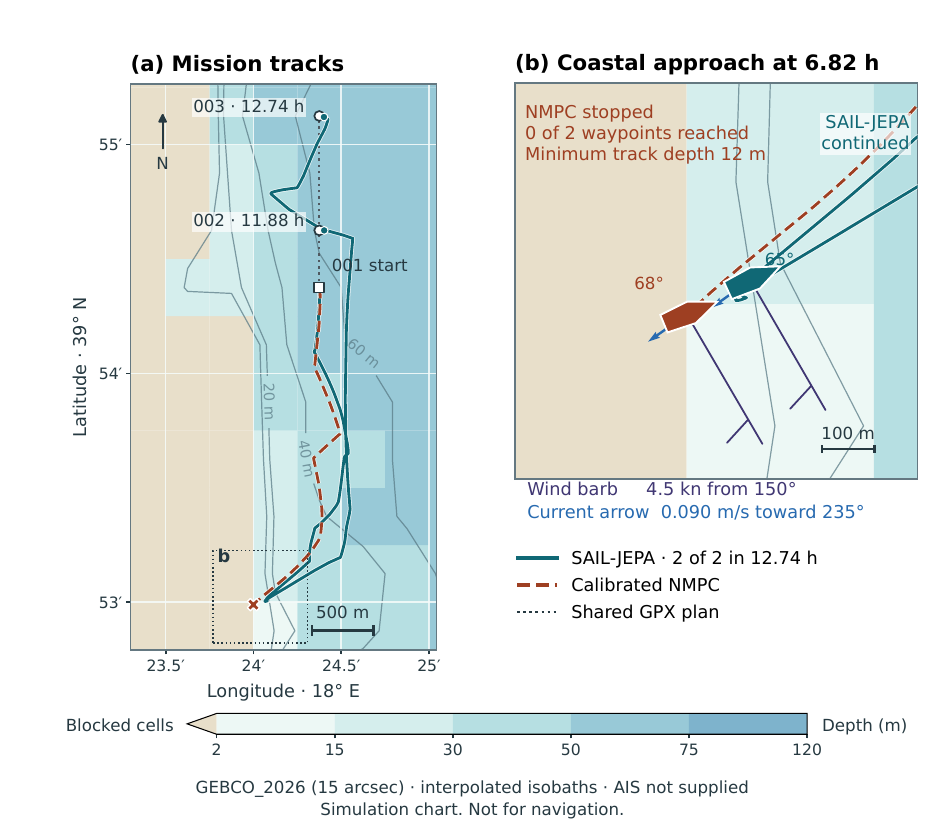}
\caption{Chart-based replay of the matched weak-wind \texttt{costiera} missions. Panel (a) shows the whole missions and their shared GPX plan. Panel (b) shows the two boat headings and local plant wind and surface current at the calibrated NMPC terminal time. Shading identifies the native GEBCO cells, and contours interpolate depth. The chart screen blocks cells shallower than 2\,m. AIS was disabled. \auditcaption}
\label{fig:costiera-chart}
\end{figure}

Figure~\ref{fig:costiera-chart} compares the complete controller and calibrated NMPC on the same weak-wind \texttt{costiera} mission. The minimum recorded executed depth was 24\,m for SAIL-JEPA and 12\,m for calibrated NMPC. Calibrated NMPC stopped at 6.82\,h, 3.08\,km from waypoint \texttt{002}, without a feasible grid command. Replaying the terminal state rejected all nine calibrated grid candidates under the chart screen. SAIL-JEPA continued offshore of that terminal position and reached both targets in 12.74\,h. Both controllers used the same chart guidance and bathymetric screen. The AIS input was masked, so the comparison concerns fixed chart constraints and environmental forcing.

\subsection{Factorial ablation under weaker wind}

The 68 factorial runs isolate the effects of cost and trim. Table~\ref{tab:factorial} reports waypoint arrivals on all 17 routes, passage times on the 15 completed under all four treatments and roll over the common observation window on each route.

\begin{table}[tbp]
\centering
\caption{Weak-wind factorial experiment. Each cell has 17 routes and 124 planned ordered targets. Time is pooled over the same 15 routes completed by all cells. Roll uses the shortest elapsed duration across the four runs on each of the 17 routes, totalling 3,981,495\,s per cell.}
\label{tab:factorial}
\small
\begin{tabular}{@{}lrrrr@{}}
\toprule
 & \multicolumn{2}{c}{Learned cost enabled} & \multicolumn{2}{c}{Learned cost zero}\\
\cmidrule(lr){2-3}\cmidrule(lr){4-5}
Metric & Trim on & Trim off & Trim on & Trim off\\
\midrule
Completed routes & 16 & 16 & 15 & 15\\
Ordered waypoint arrivals & 122 & 122 & 120 & 118\\
Pooled travel time (h) & 726.64 & 734.49 & 714.68 & 702.57\\
RMS roll (deg) & 2.686 & 2.870 & 2.751 & 2.680\\
Maximum absolute roll (deg) & 14.89 & 15.09 & 14.02 & 14.48\\
Time above 10 deg (h) & 4.26 & 5.87 & 4.47 & 5.43\\
Excess heel (deg\,s) & 9,719 & 17,235 & 11,894 & 16,126\\
\bottomrule
\end{tabular}
\end{table}

\begin{figure}[tbp]
\centering
\includegraphics[width=\linewidth]{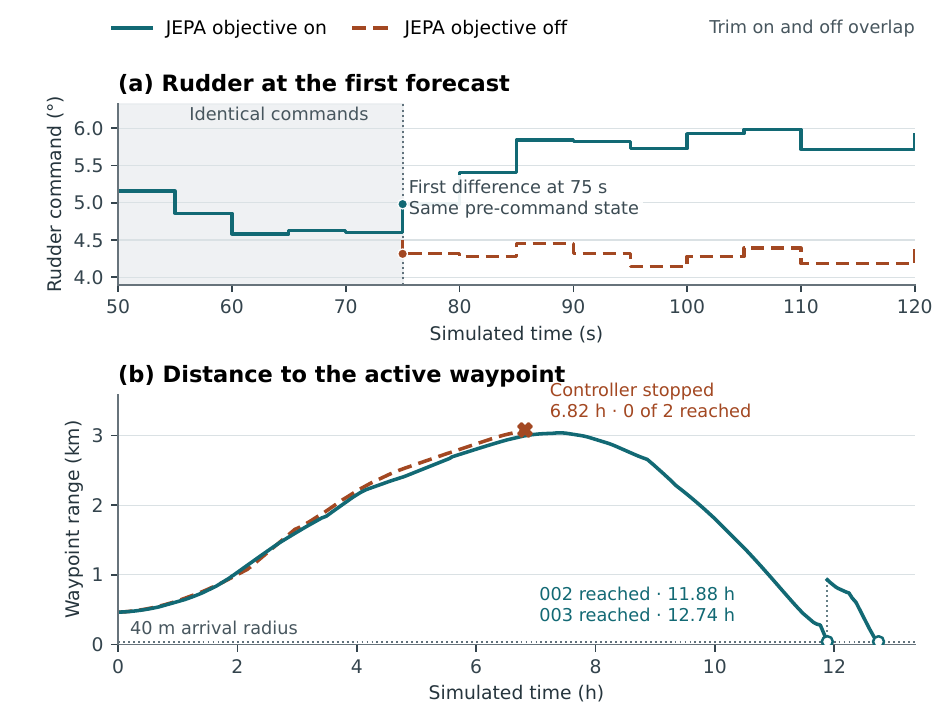}
\caption{Fixed-solver, fixed-guidance comparison on \texttt{costiera} under weaker wind. Panel (a) shows the first rudder change induced by the learned objective from the same pre-command state. Panel (b) shows range to the active waypoint, which resets at the first arrival as the target changes. The horizontal line marks the 40\,m arrival radius. The two trim settings at each cost level yielded identical traces and are overlaid. \auditcaption}
\label{fig:costiera-trace}
\end{figure}

The extra completion with the correction enabled occurred on \texttt{costiera}. Both enabled runs reached both targets in 12.74\,h. Both zero-correction runs stopped at 6.82\,h without a waypoint arrival when the grid contained no feasible command. Physical trim never activated on this route, and the two traces at each cost setting coincided (Figure~\ref{fig:costiera-trace}). On Corfu North, the zero-cost trim-off run reached 0 of 4 targets, while each of the three other settings reached 2 of 4 before the same cap.

\paragraph{First command changes across routes}
The first command difference occurred at 75\,s on 16 routes and at 2,120\,s on Taranto. Median absolute changes were $0.208^\circ$ for the rudder and $1.19\times10^{-5}$ degrees for the flap. The first changes coincided across trim settings. Eleven of the 17 occurred with affine corrections. With cost and trim enabled, the projected Hessian in Eq.~\eqref{eq:cost-interface} had rank zero, one and two in 19.8\%, 53.3\% and 26.9\% of 825,642 eligible cycles, counting eigenvalues above $10^{-10}$. Longer missions contribute more cycles.

\paragraph{How the first rudder choice changed on \texttt{costiera}}
At 75\,s the two controllers had the same state, observation history and guidance reference. All nine candidates passed screening, and both solves converged in six iterations. The first accepted fit was affine after the curvature projection, with $\ell(q)\simeq -0.022392\,q_1+0.000221\,q_2$. With the flap at $15^\circ$ to the reported precision, the selected rudder changed from $4.31^\circ$ at $j=0$ to $4.98^\circ$ at $j=1$.

\begin{table}[tbp]
\centering
\caption{First decision affected by the forecast correction on \texttt{costiera} at 75\,s. Both selected commands are evaluated under the same retained fit using unrounded angles. The $j=0$ solver used only the physical cost. The final two columns for that row are retrospective calculations.}
\label{tab:costiera-choice}
\vspace{4pt}
\small
\begin{tabular}{@{}lrrrr@{}}
\toprule
Run & Rudder & $J_{\mathrm{phys}}$ & $\ell(q)$ & $J_{\mathrm{phys}}+\ell(q)$\\
\midrule
$j=0$ & $4.31^\circ$ & $-0.573127$ & $+0.001088$ & $-0.572039$\\
$j=1$ & $4.98^\circ$ & $-0.572130$ & $-0.000905$ & $-0.573035$\\
\bottomrule
\end{tabular}
\end{table}

Table~\ref{tab:costiera-choice} illustrates the mechanism in Eq.~\eqref{eq:cost-interface}. Moving from the first command to the second increased the physical cost by 0.000997. The fitted correction decreased by 0.001993, so the combined cost fell by 0.000996. The physical gap was well below the limit in Eq.~\eqref{eq:preference-bound}. Later decisions also contributed to the arrival.

\paragraph{Travel time and heel across routes}
The learned objective increased pooled elapsed time on the common set by 11.96\,h ($+1.67\%$) with trim and 31.92\,h ($+4.54\%$) without trim. With trim, the cost-enabled run was quicker on four routes, tied on one and slower on ten. Without trim, the corresponding counts were six, one and eight. The within-cost trim contrast was a pooled reduction of 7.85\,h with the objective enabled and an increase of 12.11\,h at zero cost. The pooled interaction was $-19.96$\,h, with a median route contrast of zero. On \texttt{offshore\_final\_spokes}, the learned cost increased travel time by 32.46\,h with trim off and decreased it by 2.01\,h with trim on. Excluding that route changes the pooled interaction to $+14.51$\,h.

On the shared four-cell window, physical trim reduced pooled time above ten degrees by 1.61\,h with the cost enabled and by 0.96\,h with the cost zero. Corfu North showed an increase in exposure at both cost settings. The reductions were concentrated on the three offshore star routes. Removing those routes changes the pooled contrasts to an increase of 0.29\,h with the learned cost and 0.35\,h at zero cost. Supplement S7 shows the paired route-level effects.

\paragraph{Corfu North}
In weaker wind the calibrated and both cost-enabled runs reached two of four targets. After their closest approaches to waypoint 003 the along-target current accounted for 67--85\% of the observed regression. True wind was below 2\,m/s for 62--74\% of those intervals. This diagnosis concerns the realized tracks. It does not rule out other sailing policies (S1 and S7).

\subsection{Matched closed-loop comparison with physical and supervised objectives}
\label{sec:matched-results}

All 112 runs on the nominal 19 November departure finished, reaching all 840 ordered targets. Summing passage times after averaging over training seeds gave 515.00\,h for the physical objective, 518.39\,h for JEPA and 476.21\,h for supervision. We report this departure separately because it overlaps training.

Across the three held-out departures, 852 of 1,008 runs finished. Of the 156 remaining runs, 137 reached the time limit and 12 ran out of chart-safe headings. In seven weak-wind runs the controller found no feasible grid command with a finite cost. All runs had weather coverage through termination (S5).

\begin{table}[tbp]
\centering
\caption{Matched results on three held-out departure dates. The physical reference uses the same solver with the fitted correction zeroed. Completion and waypoint counts cover all runs. Hours sum the seed means for the 117 cases completed by all seven runs. RMS and peak roll use 5,678.51\,h of shared observation per method at 0.05\,s resolution. Peaks span all available seeds.}
\label{tab:matched-navigation}
\small
\setlength{\tabcolsep}{3.6pt}
\begin{tabular*}{\linewidth}{@{\extracolsep{\fill}}lrrrrr@{}}
\toprule
Objective & Finished & Waypoints & Hours & RMS ($^\circ$) & Peak ($^\circ$)\\
\midrule
Physical & 124/144 & 973/1,080 & 2,851.82 & 3.569 & 31.86\\
JEPA refit & 366/432 & 2,901/3,240 & 2,839.67 & 3.561 & 34.66\\
Supervised & 362/432 & 2,835/3,240 & 2,845.41 & 3.560 & 31.91\\
\bottomrule
\end{tabular*}
\end{table}

\begin{figure}[tbp]
\centering
\includegraphics[width=\linewidth]{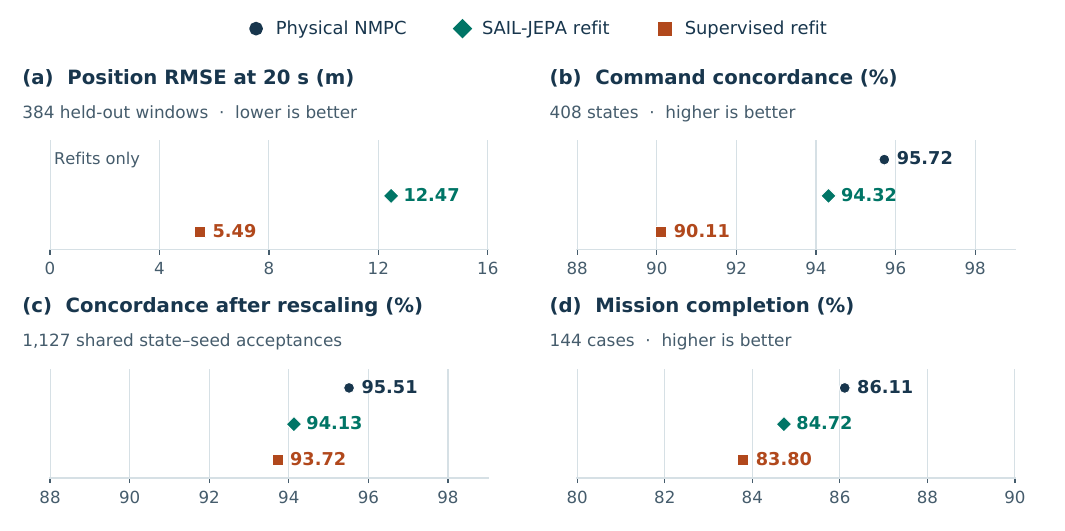}
\caption{Forecast accuracy, pairwise command ordering and closed-loop completion measure different outcomes. Panel (a) uses 384 windows. Panel (b) uses 408 states on 17 routes. Panel (c) compares the 1,127 shared accepted state--seed fits before and after matching correction ranges. Rescaling was retrospective. Panel (d) covers 144 route, departure and condition combinations on 16 routes. \auditcaption}
\label{fig:prediction-control}
\end{figure}

The physical objective completed the largest fraction of runs (Table~\ref{tab:matched-navigation}). The JEPA refits were faster than physics in 63 joint completions, tied in five and slower in 49. Relative to supervision the counts were 65, two and 50. Pooled passage times for JEPA were 0.43\% shorter than for physics and 0.20\% shorter than for supervision. Across 100,000 paired route resamples, the central 95\% ranges were $[-1.65,+0.81]\%$ against physics and $[-1.75,+1.40]\%$ against supervision. Both span zero. They quantify sensitivity to route composition under shared forcing. The RMS roll difference between any two methods was below $0.01^\circ$. Figure~\ref{fig:prediction-control} compares the ordering of the methods across the three evaluation tasks.

\begin{figure}[tbp]
\centering
\includegraphics[width=\linewidth]{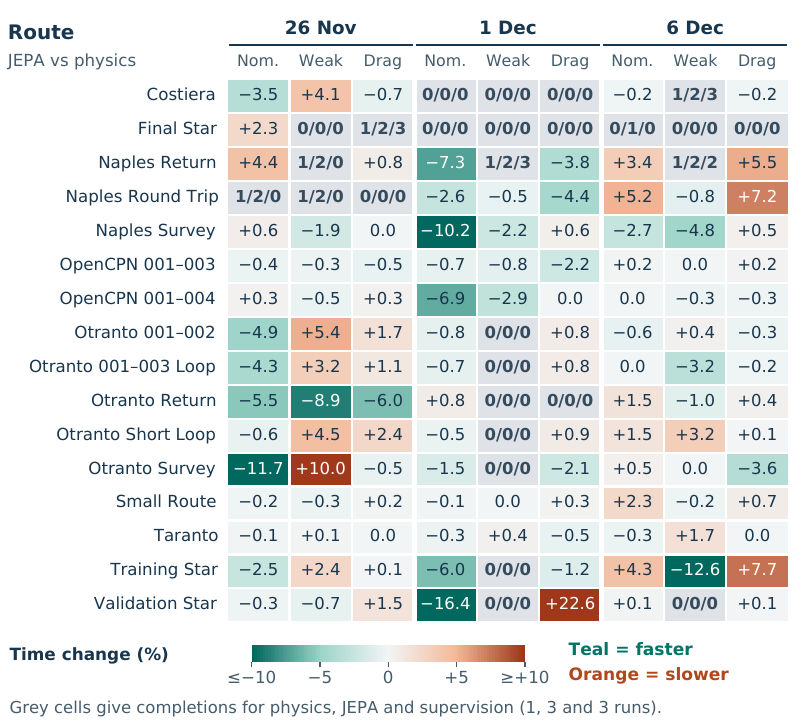}
\caption{Passage-time change for JEPA relative to the physical reference. Colored cells use the mean of three JEPA seeds on joint completions. The color scale saturates at $\pm10\%$. Gray cells give arrivals for physics, JEPA and supervision out of one, three and three runs. No stopping time is counted as a passage time. \auditcaption}
\label{fig:route-heatmap}
\end{figure}

Figure~\ref{fig:route-heatmap} shows why a time comparison alone is incomplete. All seven executions finished on Offshore Final Star in only one of nine cases. On \texttt{costiera} in weaker wind, all seven finished on 26 November and none finished on 1 December. On 6 December the reference, two of three JEPA refits and all three supervised refits finished. These departures use refitted networks and different weather from the original factorial example. The example establishes an effect for one departure, without a consistent advantage for JEPA on subsequent departures.

In the same order as Table~\ref{tab:matched-navigation}, 99.74\%, 99.76\% and 96.25\% of decisions used the accepted forecast branch. For physics that branch retained zero coefficients. The guidance and decision stage exceeded 5\,s on 31 of 30,185,036 intervals, all on the offshore training star departing on 1 December. These timings belong to the three-date comparison, separately from the original 340 missions (S7).

\subsection{Sensitivity to route selection}
\label{sec:geography}

Excluding fitting and selection routes left 90 cases on ten routes. The physical reference finished 76/90, JEPA 225/270 and supervision 222/270. The corresponding waypoint counts were 361/432, 1,071/1,296 and 1,031/1,296. On the 72 joint arrivals, pooled passage times were 457.89, 460.67 and 466.95\,h. JEPA took 0.61\% longer than physics and 1.35\% less time than supervision. Four of these ten plans reproduced the opening legs of fitting routes near Naples and Otranto. Removing these prefixes left six routes and 54 cases. Physics completed 44/54 runs, JEPA 131/162 and supervision 132/162. On the 42 joint completions, JEPA took 0.62\% longer than physics and 1.98\% less time than supervision. This additional check concerns planned geometry. It cannot establish independent exposure to new weather or geography (S7).

Omitting one route at a time moved the pooled JEPA contrast from $-0.96\%$ to $+0.62\%$ against physics and from $-1.52\%$ to $+0.54\%$ against supervision. Removing the training star reversed the first comparison. Removing the validation star reversed the second. The sensitivity to the one repeated case is reported in S5.

\subsection{Paired AIS encounters with a shared guard}

Across six paired traffic encounters, both controllers reached the same number of waypoints and stopped at the same time within each pair (Table~\ref{tab:ais-replay}). Their observed minimum centre separations differed by at most 2.73\,m. Replaying all 1,744 committed transitions with received contacts reproduced their positive predicted envelope margins. The minimum was 3.16\,m for calibrated NMPC and 3.26\,m for SAIL-JEPA, both in the single-ferry case.

\begin{table}[tbp]
\centering
\caption{Outcomes with a common AIS guard. WP is the count of ordered arrivals over the planned targets. Elapsed time, waypoint count and terminal status were identical in every pair. The minimum centre separations therefore use both the full and common observation windows. Guard indicates termination before the next command because the tested grid had no admissible candidate. Cap denotes the configured encounter window.}
\label{tab:ais-replay}
\small
\setlength{\tabcolsep}{4pt}
\begin{tabular}{@{}lrrrrl@{}}
\toprule
 & & & \multicolumn{2}{c}{Min. separation (m)} & \\
\cmidrule(lr){4-5}
Case & WP & Time (s) & Calibrated & SAIL-JEPA & End \\
\midrule
Small, no AIS & 2/2 & 1,915 & -- & -- & Complete \\
Small, ferry & 2/2 & 2,155 & 76.42 & 76.49 & Complete \\
Small, three contacts & 0/2 & 150 & 79.32 & 79.33 & Guard \\
Otranto Survey & 1/12 & 155 & 93.02 & 93.69 & Guard \\
Otranto Return & 0/8 & 100 & 120.06 & 120.06 & Guard \\
Naples Return & 0/8 & 1,800 & 231.45 & 234.18 & Cap \\
\bottomrule
\end{tabular}
\end{table}

\begin{figure}[tbp]
\centering
\includegraphics[width=.94\linewidth]{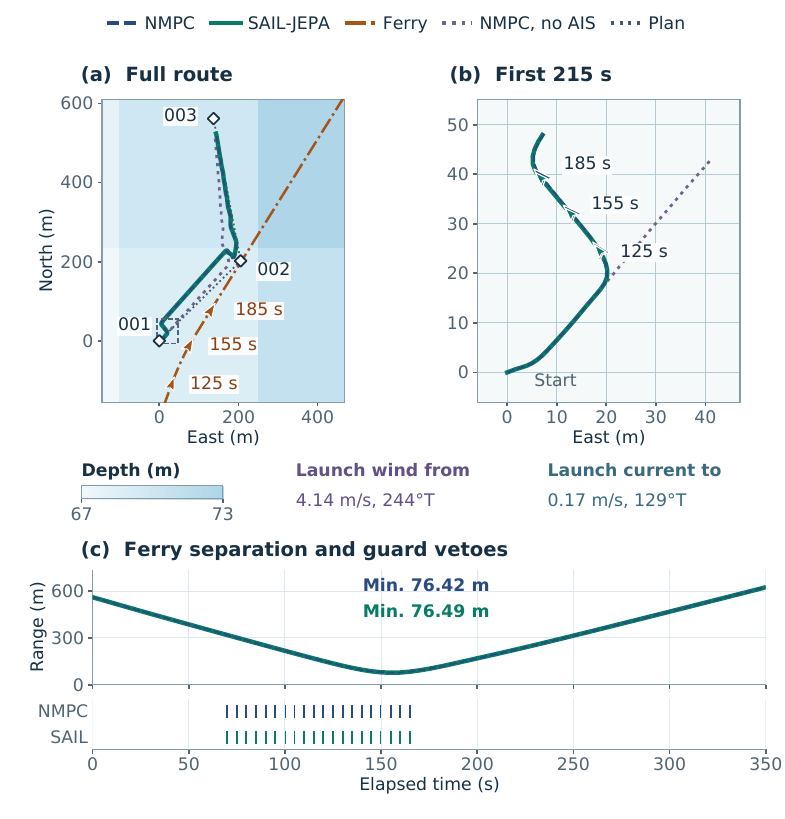}
\caption{Single-ferry replay on Small Route. Panel (a) shows tracks over GEBCO bathymetry. Panel (b) enlarges the first 215\,s and includes the no-traffic reference. Both panels use metres from launch. Heading markers at 125, 155 and 185\,s show the nearly coincident guarded tracks. Panel (c) shows sampled centre separation and native-step minima. Ticks mark guard vetoes. \auditcaption}
\label{fig:ais-replay}
\end{figure}

The single-ferry case shows where the shared course screen affected the run. Relative to its own no-AIS control, each controller applied identical commands through 85\,s. At 90\,s, from the same pre-command state, the traffic screen shifted the reference heading from about $22^\circ$ to $4^\circ$ true. At 165\,s the SAIL-JEPA boat's heading was $315^\circ$ with traffic and $13^\circ$ in its no-AIS control. The closest encounters occurred at approximately 156\,s (Figure~\ref{fig:ais-replay}). Overlaying the same exogenous ferry track on the no-AIS executions gives centre minima of 59.95\,m for calibrated NMPC and 59.98\,m for SAIL-JEPA. Both guarded runs completed the route in 2,155\,s, 240\,s after their no-AIS counterparts. The first target was reached at 1,085\,s by calibrated NMPC and 1,095\,s by SAIL-JEPA.

In each of the three multi-contact synthetic cases, the guard terminated both runs before another command could be executed. The observed minima at those endpoints describe the recorded approach up to termination. The Naples replay reached the 1,800\,s window without a traffic veto in either arm. It measures separation during the observation window under archived traffic, with no induced avoidance manoeuvre in that pair.

\section{Discussion}

\paragraph{What the correction changed}
On \texttt{costiera}, the two commands differed little in physical cost. The affine correction was sufficient to reverse their order (Figure~\ref{fig:cost-landscape}). After that decision, the controller received a different observation at each subsequent solve. The factorial experiment isolates the effect of enabling the correction over the mission. It cannot attribute the arrival to a single rudder movement. The two trim settings reproduce one recovery because trim never activated. The recovery on Corfu North under increased damping remains attributable only to the complete system.

\paragraph{Prediction, ranking and navigation}
Supervision reduced displacement error, yet its larger changes to the physical objective disturbed command ordering more often. Matching the two correction ranges reduced the concordance gap on shared acceptances from 4.66 to 0.41 percentage points. This retrospective calculation leaves fit acceptance and closed-loop performance untested at the rescaled magnitudes. The physical objective already ordered 95.72\% of pairs correctly. The original correction repaired 64 pairwise errors but introduced 315. This asymmetry explains why accurate motion prediction alone is a poor criterion for choosing the weight of a learned intervention. The physical predictor also had access to simulated wave phase, and the 20\,s ranking criterion uses the engineering preferences of its own objective. Both features favor the physical reference. The marine task introduces a different test because guidance and optimization respond to new measurements every 5\,s.

\paragraph{Interpreting the passage times}
Short passage times on shared completions can coexist with more failures on difficult missions. We therefore retain the full denominator for completion and report passage time conditionally. The training and validation stars accounted for 71.1\% of the physical reference time on joint completions. The sign of the comparison with physics changed when we omitted the training star. On a long passage, a small change near a tack threshold can alter subsequent wind exposure. In the repeated case examined in S5, two runs reached the first ten targets at identical times but differed in their subsequent maneuvers and finished 1.69\,h apart. Four of the ten plans identified as distinct by filename repeat training legs exactly. Even the six remaining plans can share waters and weather with the development data.

\paragraph{Motion and operational limits}
In the factorial experiment, the lowest pooled exposure above $10^\circ$ occurred with cost and trim enabled. The fastest common passages occurred with both disabled. The illustrative nominal roll period, $2\pi\sqrt{I/K}\simeq2.42$\,s for $I\simeq19.56$\,kg\,m$^2$ and $K\simeq131.78$\,N\,m/rad, explains why 5\,s samples can miss peaks. In the matched study, the JEPA refits reached a peak of $34.66^\circ$ over shared intervals at 0.05\,s resolution. Logging every 5\,s captured only $20.81^\circ$ on those intervals. Wave periods of 5.73--6.93\,s at the centers of the held-date patches also leave limited phase information at the slower cadence. The poor coverage of heave intervals cautions against treating dispersion as a calibrated safety margin.

The equilibrium, decay and integration tests verify properties of the implemented plant. Measurements of resistance, free decay and wave response are still needed to identify the vessel coefficients. The predicted attitude bounds apply at shooting nodes. They do not establish protection against capsize, breaking waves or transient loss of rudder immersion. The archival record establishes validity times of the fields, but not when an onboard receiver could have acquired each forecast. The shared AIS guard terminated three multi-contact pairs. Traffic-rule compliance, continued operation after a veto, onboard latency and real load and motion response require independent validation.

\section{Conclusions}
SAIL-JEPA v1 maps action-conditioned forecasts to a bounded cost over continuous rudder and flap commands. The bound identifies decisions for which the correction could overturn a physical preference. Replaying a coastal decision and switching the cost on and off established one route-specific recovery. In the matched study, the physical reference had the highest completion rate, while the JEPA refits had the shortest pooled time on common completions. Route composition could reverse the time advantage. The evidence supports a transparent way to test learned intervention in sailing control and leaves a general benefit of joint-embedding training unproven.

\begingroup\singlespacing\section*{Supplementary material}
S1 describes routes, the factorial experiment and Corfu North. S2 contains the original outcome and waypoint tables. S3 describes the paired traffic replays. S4 documents the refits, rankings and Small Route subset. S5 reports the 16-route matched comparison, including the archive extension and numerical replay. S6 documents the exploratory v2 studies. S7 reports numerical checks of the plant, ranking and route sensitivity, timing, and extended figures. The data deposit supplies machine-readable evidence for S2 and S4--S7.

\section*{Supplementary videos}
The linked I-BOAT replays show tracks, attitude, actuator angles, and forcing at a fixed GitHub revision.

\begin{enumerate}\setlength{\itemsep}{1pt}\setlength{\parskip}{0pt}
\item \href{https://github.com/cdistante/sail-jepa/blob/36658006ce1120a568a67bfa7101bf80ce1bb47f/README.md\#nominal-controller-comparison}{\textbf{Offshore Final Star}}. Calibrated NMPC and SAIL-JEPA reach 16/16 targets in 128.41 and 131.27\,h under nominal conditions.
\item \href{https://github.com/cdistante/sail-jepa/blob/36658006ce1120a568a67bfa7101bf80ce1bb47f/README.md\#before-and-after-weather-fine-tuning}{\textbf{Offshore Final Star before and after fine-tuning}}. Both earlier standalone models reach 16/16 targets in 120.90 and 139.37\,h, respectively.
\item \href{https://github.com/cdistante/sail-jepa/blob/36658006ce1120a568a67bfa7101bf80ce1bb47f/README.md\#small-route--synthetic-ferry-encounter}{\textbf{Small Route with a synthetic ferry}}. Both controllers reach 2/2 targets in 2,155\,s under the shared guard (Figure~\ref{fig:ais-replay}).
\item \href{https://github.com/cdistante/sail-jepa/blob/36658006ce1120a568a67bfa7101bf80ce1bb47f/README.md\#otranto-survey--synthetic-crossing-traffic}{\textbf{Otranto Survey with crossing traffic}}. The guard stops both runs at 155\,s after 1/12 targets (Table~\ref{tab:ais-replay}).
\end{enumerate}

\section*{Data and code availability}
The versioned \href{https://doi.org/10.5281/zenodo.25504831}{Zenodo dataset} \citep{distante2026data} preserves the original S2 tables and the S4--S6 evidence and adds the S7 checks under CC BY 4.0. The \href{https://github.com/cdistante/sail-jepa/releases/tag/v1.1-paper}{paper release} includes the MIT-licensed v1 code and verification scripts. The \href{https://github.com/cdistante/sail-jepa/releases/tag/v2.0-experimental}{v2 pre-release} remains experimental. The numerical tests and table checks run without the mission archives. Full trajectory replay additionally requires the original marine fields, waypoint snapshots, trained weights, and compiled solver assets. The deposit provides derived observations and summaries. It does not redistribute those external products or the full simulation traces.

Replay uses NOAA GFS wind, Copernicus Mediterranean waves and currents, and GEBCO bathymetry. Taranto uses M\'et\'eo-France SMOC via Open-Meteo \citep{noaagfs2026,copernicusmed2026,gebco2026,openmeteo2026}.

\section*{CRediT authorship contribution statement}
\AuthorContributions

\section*{Funding}
\FundingStatement

\section*{Declaration of competing interest}
\CompetingInterests

\section*{Declaration of generative AI and AI-assisted technologies in the manuscript preparation process}
\AIReviewStatement

\section*{Acknowledgements}
The author thanks Mr. Arturo Argentieri from CNR-ISASI, Italy, for his technical contribution to the multi-GPU computing facilities.

\endgroup
\appendix
\section{Exploratory extension with high-rate inertial observations}
\label{app:v2}

S6 examines an exploratory model with 150 delayed inertial samples over 15\,s, a phase-masked physical rollout, residual prediction, command modulation, and paired training. Optional slow adaptation uses only matured errors after the current decision. A separate tactical head compares guide-approved tacks. The pilots cover selected routes and partial legs. They do not replicate the 16-route comparison.

\paragraph{Motion readout}
We tested a harmonic readout combining delayed vertical acceleration, four satellite positioning fixes and the local wave period and direction on Offshore Final Star over 7--18 December 2026. The 360 histories supplied 3,240 candidate branches. At 20\,s the JEPA heave RMSE fell from 0.286 to 0.166\,m, pitch from $1.331^\circ$ to $0.965^\circ$ and roll from $2.486^\circ$ to $2.157^\circ$. With the same readout, the supervised model achieved 0.179\,m, $0.993^\circ$ and $2.092^\circ$, respectively. The added readout did not change the best scored grid command in these JEPA tests and was evaluated only in open loop.

\paragraph{Matched pilot replays}
We replayed the v1 seed-42 refit under the v2 solver and state-masking protocol in 27 cases. V1 retained its low-rate inputs and received no 10\,Hz inertial stream. Nine were complete Small Route trials, nine measured first-hour progress and nine covered only the first offshore leg with a six-hour cap. In the last group both versions reached the target in the same five cases. V1 took 52,495\,s and v2 took 45,890\,s in aggregate. The higher-drag case on 12 December alone saved 6,860\,s. Across the four other arrivals, v2 took 255\,s longer. The difference between v2 with and without paired tactical advice was 65\,s across the five arrivals. These results do not isolate an advantage of the tactical head or establish a general time gain.

\begingroup
\singlespacing\small\raggedright
\setlength{\bibsep}{4pt plus 1pt minus 1pt}
\bibliographystyle{elsarticle-harv}
\bibliography{references}
\endgroup

\end{document}